\pdfoutput=1

\documentclass[lettersize,journal]{IEEEtran}
\usepackage{cite}
\usepackage[bookmarks=true, colorlinks=false,
    linkcolor=black,
    filecolor=mrobota,
    urlcolor=cyan]{hyperref}
\usepackage{amsmath}
\usepackage{algorithmicx}
\usepackage{algpseudocode}
\usepackage{adjustbox}

\usepackage{amsfonts, amssymb}
\usepackage{algorithm}
\usepackage{soul}
\usepackage{tabularx}
\usepackage[dvipsnames]{xcolor}
 \usepackage[font=small,skip=3pt]{caption}

\usepackage{subcaption}
\usepackage{adjustbox}
\usepackage{booktabs}
\usepackage{graphicx}
\usepackage{csvsimple}
\usepackage{amsthm}
\usepackage{tikz}
\usepackage{pgf}
\usepackage{import}
\usepackage{pgfplots}
\usepackage{pgfplotstable}
\usepgfplotslibrary{fillbetween}
\usepackage{multirow}
\usepackage{siunitx}
\usepackage{svg}

\usepackage[utf8]{inputenc}

\DeclareMathOperator*{\argmax}{arg\,max}
\DeclareMathOperator*{\argmin}{arg\,min}
\newtheorem*{problem}{Problem}

\usepackage{stackengine}
\usepackage{color}
\usepackage{todonotes}
\usepackage{amssymb}
\usepackage{mathtools}

\usepackage{booktabs}   %
\usepackage{array}      %
\usepackage{makecell}   %
\usepackage{pifont}     %

\usepackage{orcidlink}
\newcommand{\noboxorcid}[1]{%
  {\hypersetup{pdfborder={0 0 0}}\href{https://orcid.org/#1}{\orcidlink{#1}}}%
}

\usepackage{comment}
\makeatletter
\title{\Large \textbf{FERN:} Fourier Evidential Regression Network for Robotic Information Gathering}
\newcommand{\rev}[1]{#1}
\newcommand{\inbluenote}{}
\author{{Sourav Raxit$^{1}$\noboxorcid{0000-0003-1196-2435}}, {Abdullah Al Redwan Newaz$^{1^*}$\noboxorcid{0000-0003-1140-8119}}
\thanks{
This work is supported in part by the U.S. EPA grant BR-02F47801-5010M.}
\thanks{$^{*}$Corresponding author: Abdullah Al Redwan Newaz.
$^{1}$S. Raxit and A. A. R. Newaz are with the Department of Computer Science, LSU New Orleans, New Orleans, LA 70148, USA (email: \{sraxit, aredwann\}@lsuneworleans.edu).}
}
\begin{document}
    \maketitle
    \raggedbottom
    \begin{abstract}
    Robotic Information Gathering (RIG) relies on the uncertainty quantification of an inference model to identify critical regions of a spatial field for efficient data collection. Gaussian processes (GPs) with stationary and nonstationary kernels have been widely adopted for spatial modeling. However, existing RIG algorithms struggle to capture prediction uncertainty accurately in real-world spatial data, where variability differs across locations, leading to poor map construction.
We propose a Fourier Evidential Regression Network (FERN) that provides calibrated uncertainty estimates and disentangles aleatoric uncertainty from observation noise and epistemic uncertainty from observed data. Learning uncertainty in this form enables RIG systems to generate high-fidelity maps. 
Building on this, we propose an importance sampling-based information-theoretic planning algorithm that exploits FERN's superior uncertainty quantification to collect more informative data around high-error regions, further improving prediction accuracy. 
We evaluate FERN on elevation mapping tasks, where it delivers better accuracy and uncertainty quantification than commonly used GP-based probabilistic models with popular nonstationary kernels.
 Field experiments demonstrate that the proposed method guides an Autonomous Aerial Vehicle (AAV) in collecting aerial imagery over a coastal marshland site. Videos of real-world and simulated experiments, and high-resolution versions of the figures are available at \url{https://fern-rig.github.io/}.

    \end{abstract}
    \section{Introduction}
    Robotic Information Gathering (RIG) systems support a wide range of applications, including precision agriculture, wildfire monitoring, oil spill detection, planetary exploration, disaster response, and marine robotics. In large-scale environmental monitoring, RIG relies on an inference model that both predicts an accurate map of the underlying phenomenon and quantifies its prediction uncertainty reliably. Under limited sensing and computational budgets, the robot uses this uncertainty to focus data collection where modeling error is greatest.
Despite significant recent advances, current RIG systems often struggle to handle uncertainty arising from sparse and noisy sensor data in continuous spaces.

Early robotic information gathering and informative path planning methods often relied on local or gradient-based optimization, which can be efficient but may lack global optimality guarantees~\cite{hollinger2014sampling}. Recent source-seeking strategies formulate the problem as online robotic information gathering, where mobile robots estimate unknown source-density fields and use the learned model to guide exploration and exploitation~\cite{chen2025distributed}. Biological mechanisms such as ant homing~\cite{dupeyroux2019antbot} motivated further source-seeking techniques~\cite{wang2022robotic, jing2021recent}.
While computationally tractable, many adaptive-navigation and source-seeking approaches rely on reactive, gradient-based, or heuristic motion policies rather than probabilistic predictive models with calibrated uncertainty~\cite{kitts2018adaptive,lee2021multiple}, which miss the multimodality and sharp fronts of these fields. Moreover, standard GP-based RIG methods often rely on stationary kernels, whose uncertainty estimates may fail to reflect true prediction error in non-stationary environmental fields~\cite{chen2024adaptive,chen2024poam}.

\begin{figure}[t]
    \centering

    \includegraphics[width=0.48\textwidth]{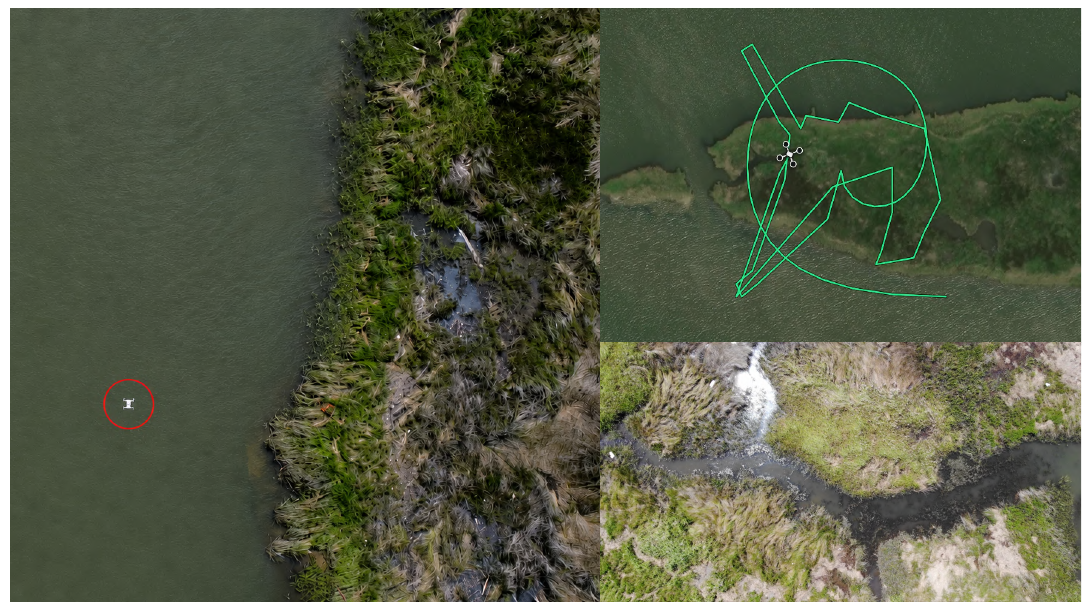}

    \caption{ Marshland field experiment. Left: AAV (red circle) collecting aerial imagery. Top right: AAV trajectory (green) on a satellite map. Bottom right: onboard-camera close-up of marsh vegetation.}
    \label{fig:physical_exp}
\end{figure}

More recent advancements have introduced online Gaussian Process (GP) methods~\cite{chen2024poam,chen2022ak,manjanna2022scalable,best2020decentralised,ali2023autonomous} for online field estimation and planning.
Recent studies on GP-based probabilistic models for robotic information gathering have highlighted limitations in computational scalability and uncertainty estimation under non-stationary spatial fields~\cite{chen2024adaptive,jakkala2026schur}.
First, although GPs provide predictive uncertainty, standard GP regression commonly assumes homoscedastic observation noise and therefore does not explicitly disentangle spatially varying aleatoric uncertainty from epistemic uncertainty, despite the importance and subtlety of this distinction in uncertainty-aware learning~\cite{bickfordsmith25}. Second, exact and sparse GP inference cost grows with the size of the accumulated observation set, an overhead that compounds as extended missions gather ever more data~\cite{ma2017informative}. Third, information-theoretic planners frequently use max entropy-based greedy planner, resulting in suboptimal trajectories and inferior map generations.

\textbf{Contribution:} To address these limitations, (i) we introduce the
Fourier Evidential Regression Network (FERN), which separates aleatoric from
epistemic uncertainty through second-order risk minimization over the
predictions of a Fourier residual network, and we show that learning the two
separately improves predictive accuracy and calibration rather than only
enriching the reported uncertainty. (ii) We define the information gain
objective over the total variance, which captures both sources at once: where
the model lacks data, and where the environment itself demands denser
sampling. Importance sampling and a heuristic Traveling Salesman Problem
(TSP) solver convert this objective into a route toward high-error regions,
over which we generate a kinematically feasible trajectory. (iii) FERN outperforms existing
methods in modeling accuracy and uncertainty quantification on active digital
elevation mapping, water quality mapping, and real-world AAV-based marshland
monitoring (Fig.~\ref{fig:physical_exp}). We will open-source the code for
future research.

    \section{Problem Formulation}
    Robotic Information Gathering (RIG) enables autonomous robots to efficiently explore and model unknown spatial fields under motion constraints. Consider a robot operating in a continuous spatial domain $\mathcal{D} \subset \mathbb{R}^2$ with the objective of learning an unknown scalar field $f: \mathcal{D} \rightarrow \mathbb{R}$. The robot collects a noisy measurement $y$ at a collection location $\mathbf{x} \in \mathcal{D}$ such that $y = f(\mathbf{x}) + \epsilon$, where $\epsilon \sim \mathcal{N}(0, \sigma_{\text{noise}}^2)$. We denote the robot state at time $t$ by $\mathbf{s}_t$, and we take each sample location $\mathbf{x}_t$ to be the position component of the visited state $\mathbf{s}_t$. The motion is subject to kinematic constraints: a maximum velocity, $v_{\max}$, such that $\|\mathbf{s}_{t+1} - \mathbf{s}_t\| \leq v_{\max} \Delta t$, and the requirement that $\mathbf{s}_t \in \mathcal{Z}_{\text{feasible}}$, the collision-free state space excluding static and dynamic obstacles~\cite{lavalle2006planning}.

We formulate the information gathering process as sequential decision-making over episodes $\mathcal{E} = \{0, 1, \dots, E\}$. At episode $e \in \mathcal{E}$, the robot starts from a state $\mathbf{s}_1 \in \mathcal{Z}_{\text{feasible}}$ and executes an informative trajectory $\mathcal{C}_e = \{\mathbf{s}_1, \mathbf{u}_1, \dots, \mathbf{s}_{N_e}, \mathbf{u}_{N_e}\}$, where $\mathbf{u}_t$ is a control input from the control set $\mathcal{U}$. Along this trajectory the robot acquires $N_e$ pairs by stacking the coordinate matrix $[\mathbf{x}_1, \dots, \mathbf{x}_{N_e}]^\top$ and the corresponding measurement vector $[y_1, \dots, y_{N_e}]^\top$, which we accumulate into the dataset $\mathcal{S}_e = \mathcal{S}_{e-1} \cup \{(\mathbf{x}_t, y_t)\}_{t=1}^{N_e}$. We train a probabilistic model $\mathcal{F}_{\boldsymbol{\Phi}}$ on $\mathcal{S}_e$ that provides a predictive mean $\mu_e: \mathcal{D} \rightarrow \mathbb{R}$ and a total predictive variance $\sigma_{\text{total}}^{2}: \mathcal{D} \rightarrow \mathbb{R}_{\geq 0}$ over the field.

The efficacy of RIG hinges on the calibration of the predictive variance $\sigma_{\text{total}}^{2}$. A well-calibrated model reports high uncertainty where the prediction error is large and low uncertainty elsewhere, allowing an information-theoretic planner to act as a faithful surrogate for minimizing the unknown true error. GP regression with stationary kernels violates this property, assigning high uncertainty to sparsely sampled regions regardless of the actual error, while nonstationary variants improve calibration only partially and at the cost of accuracy. A further limitation is that a single variance conflates two distinct sources of uncertainty: aleatoric uncertainty $\sigma_{\text{ale}}^2$ from irreducible observation noise (ideally $\sigma_{\text{ale}}^2 \approx \sigma_{\text{noise}}^2$), and epistemic uncertainty $\sigma_{\text{epi}}^2$ from limited data, so that $\sigma_{\text{total}}^{2} = \sigma_{\text{ale}}^2 + \sigma_{\text{epi}}^2$. Only the epistemic term is directly reducible through additional sampling\rev{, but
the acquisition signal is the total predictive variance $\sigma_{\text{total}}^{2}$ throughout the
mission (Sec.~\ref{subsec:IS}).}

\begin{problem}
Given a robot with kinematic motion constraints and the dataset $\mathcal{S}_e$ collected up to episode $e$, learn a probabilistic model $\mathcal{F}_{\boldsymbol{\Phi}}$ that yields a calibrated predictive mean $\mu_e$ together with disentangled uncertainty estimates $(\sigma_{\text{ale}}^2, \sigma_{\text{epi}}^2)$, and select an informative trajectory $\mathcal{C}_e$ whose visited states remain in $\mathcal{Z}_{\text{feasible}}$ and respect the velocity bound, so as to minimize the expected prediction error over all query locations $\mathbf{x}' \in \mathcal{D}$:
\begin{equation}
\begin{aligned}
\arg\min_{\mathcal{C}_e} \quad
& \mathbb{E}_{\mathbf{x}' \sim \mathrm{Unif}(\mathcal{D})}
\!\left[\operatorname{error}\!\left(f(\mathbf{x}'),\, \mu_e(\mathbf{x}')\right)\right] \\
\text{s.t.} \quad
& \mathbf{s}_t \in \mathcal{Z}_{\text{feasible}}, \\
& \|{\mathbf{s}}_{t+1} - {\mathbf{s}}_t\| \leq v_{\max} \Delta t,
\quad \forall t \in \{1, \dots, N_e\}.
\end{aligned}
\label{eq:objective}
\end{equation}
\end{problem}
Since the ground-truth field $f$ is unknown, Eq.~\eqref{eq:objective} cannot be optimized directly. \rev{We instead approximate it with a surrogate objective that directs sampling
toward regions of high predictive variance $\sigma_{\text{total}}^{2}$. This surrogate is faithful
only when $\sigma_{\text{total}}^{2}$ is well calibrated, a calibration we obtain by learning it in
disentangled form, as an aleatoric and an epistemic component (Sec.~\ref{sec:uq}).}

    \section{Uncertainty Quantification using Deep Evidential Regression}
    \label{sec:uq}
    \subsection{Deep Evidential Regression for RIG Systems}
To enable joint aleatoric and epistemic uncertainty decomposition over the measurement space $\mathcal{Y} \subset \mathbb{R}$ (with $y \in \mathcal{Y}$), we employ DER~\cite{amini2020deep}.
    Conventional learning models perform \emph{first-order} risk minimization over a
    hypothesis space $\mathcal{H}_{1}$ of mappings $\Theta \to \mathbb{P}(\mathcal{Y})$,
    i.e.\ parametric likelihoods $p(y \mid \boldsymbol{\theta})$ with
    $\boldsymbol{\theta} \in \Theta$. DER instead performs \emph{second-order} risk
    minimization over a second hypothesis space $\mathcal{H}_{2}$ of mappings
    $\mathcal{M} \to \mathbb{P}(\Theta)$, i.e.\ probability density functions
    $p(\boldsymbol{\theta} \mid \boldsymbol{m})$ indexed by $\boldsymbol{m} \in \mathcal{M}$. By placing a distribution over the parameters of the
    data-generating likelihood, the network expresses uncertainty about the likelihood
    itself, not only about $y$.
    For a regression task, $\mathcal{H}_{1}$ is the family of normal distributions with
    $\boldsymbol{\theta} = (\mu, \sigma^{2})$, and $\mathcal{H}_{2}$ is taken as the
    conjugate Normal-Inverse-Gamma (NIG) family with four parameters, i.e.,
    $\boldsymbol{m}=(\gamma, \nu, \alpha, \beta)$, where $\nu, \beta > 0,\ \alpha > 1$. A neural
    network $\mathcal{F}_{\boldsymbol{\Phi}}$ maps each spatial input $\mathbf{x}$ to the evidential parameter vector
    $\boldsymbol{m}$ as:
    \begin{equation}
        \mathcal{F}_{\boldsymbol{\Phi}}(\mathbf{x})
    = \bigl(\gamma(\mathbf{x}),\,
            \nu(\mathbf{x}),\,
            \alpha(\mathbf{x}),\,
            \beta(\mathbf{x})\bigr),\label{eqn:fern}
    \end{equation}
    where a positivity-enforcing activation enforces $\nu,\beta>0$ and $\alpha>1$.
    This induces the hierarchical model
    \begin{align}
      y \mid \mathbf{x} &\sim \mathcal{N}\!\bigl(\mu(\mathbf{x}),\, \sigma^{2}(\mathbf{x})\bigr), \\
      \mu(\mathbf{x})    &\sim \mathcal{N}\!\bigl(\gamma(\mathbf{x}),\,
                              \sigma^{2}(\mathbf{x})\,\nu(\mathbf{x})^{-1}\bigr), \\
      \sigma^{2}(\mathbf{x}) &\sim \Gamma^{-1}\!\bigl(\alpha(\mathbf{x}),\, \beta(\mathbf{x})\bigr).
    \end{align}
    
    Given the predicted NIG parameters, the field estimate and its uncertainty
    decomposition are available in closed form. The predictive mean is $\gamma(\mathbf{x})$, and the total predictive variance is 
    \begin{equation}\label{eqn:total_uncertainty}
            \sigma_{\text{total}}^{2}(\mathbf{x})
        = \underbrace{\frac{\beta(\mathbf{x})}{\nu(\mathbf{x})\,[\alpha(\mathbf{x})-1]}}_{\text{epistemic}}
        + \underbrace{\frac{\beta(\mathbf{x})}{\alpha(\mathbf{x})-1}}_{\text{aleatoric}}
        =\frac{\beta(\mathbf{x})\,(\nu(\mathbf{x})+1)}{\nu(\mathbf{x})\,[\alpha(\mathbf{x})-1]},
    \end{equation}
    
    In the initial phase of a mission, when the DER has been trained on only limited pilot data, the decomposition of $\sigma_{\text{total}}^{2}$ in the Eqn.~\eqref{eqn:total_uncertainty} into its aleatoric and epistemic parts is not yet well calibrated. Our  experiments (Section~\ref{sec:experiment}) show that this calibration improves as observations accumulate\rev{, while $\sigma_{\text{total}}^{2}$
remains a stable acquisition signal throughout.}

\subsection{FERN Architecture}
    
\begin{figure}[htb]
    \centering
    \includegraphics[width=0.94\linewidth]{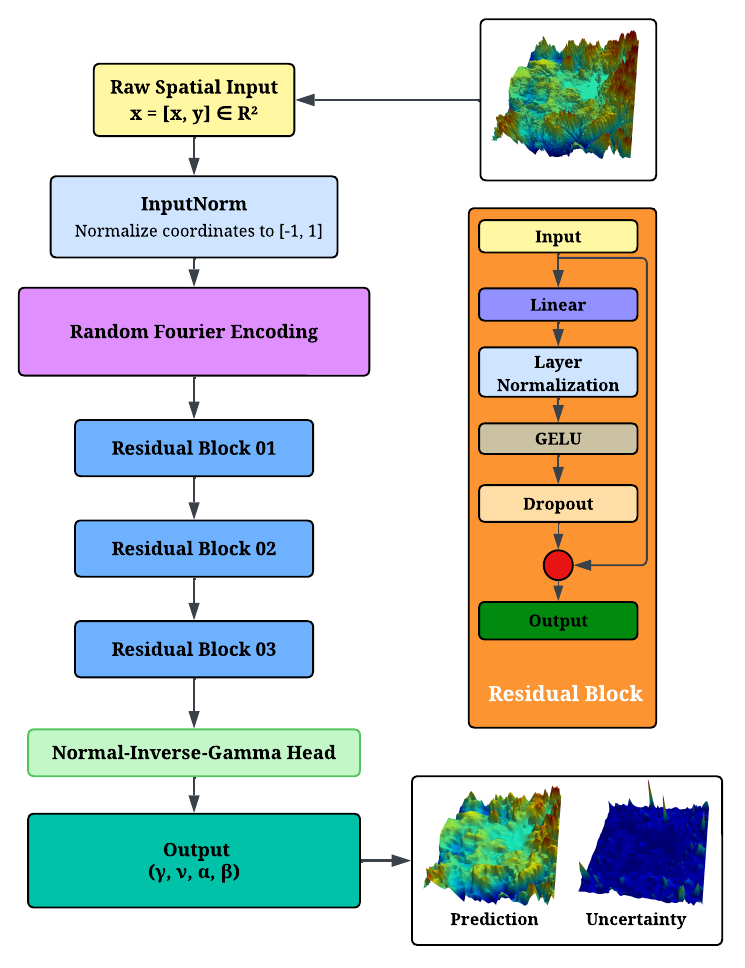}
    \caption{Proposed FERN architecture. 
    }
    \label{fig:der_flow_diagram}
\end{figure}

        The FERN network $\mathcal{F}_{\boldsymbol{\Phi}}$, maps each spatial input $\mathbf{x}$ to NIG parameters as shown in~\eqref{eqn:fern} through a cascade of frozen encoding layers, a trainable residual backbone $\rho_{\boldsymbol{\Phi}}$ based on a \emph{Fourier Feature MLP}, and a Normal-Inverse-Gamma (NIG) output head $(\gamma, \nu, \alpha, \beta)$, as illustrated in
    Fig.~\ref{fig:der_flow_diagram}.
    For a batch $\mathbf{x}_{1:N}$ of $N$ input points, the network pipeline is:
\begin{equation}
\begin{aligned}
\mathbf{x}_{1:N}
  &\xrightarrow{\mathrm{norm}}
  \bar{\mathbf{x}}_{1:N}
  \xrightarrow{\mathrm{RFF}}
  \boldsymbol{\phi}_{1:N} 
  &\xrightarrow{L\;}
  \mathbf{h}^{(L)}_{1:N}
  \xrightarrow{\mathrm{NIG}}
  (\gamma,\nu,\alpha,\beta)_{1:N}
\end{aligned}
\end{equation}
    with $D{=}256$, $H{=}256$, $L{=}3,$  and dropout probability $0.1$.
    Although Fourier features have been used in different applications, such as
3D shape reconstruction~\cite{tancik2020fourier}, fluid
mechanics~\cite{karniadakis2021physics}, and SLAM~\cite{zhu2022nice}, they
have not been integrated with DER~\cite{amini2020deep}, especially in the
application of RIG.
    We propose a \emph{Fourier Feature MLP}~\cite{tancik2020fourier} as the backbone instead of a standard multilayer perceptron (MLP). This is because when a standard MLP predicts $\hat{y}$ from a spatial coordinate $\mathbf{x}$, we observe two major limitations: (i) \emph{spectral bias}, an implicit low-pass inductive bias that yields over-smoothed predictions, and (ii) a related inability to capture the high-frequency spatial structure present in complex scalar fields~\cite{tancik2020fourier}.  
    
    \textbf{Input normalisation.}
    Spatial coordinates are min-max normalized to $\bar{\mathbf{x}} \in [-1,1]^2$, decoupling the Fourier frequency scale from the physical coordinate system.

    \textbf{Random Fourier encoding.}
    The normalised coordinates are lifted into a $2D$-dimensional feature space via a fixed
    random Fourier feature (RFF) map:
    \begin{equation}
        \mathrm{RFF}(\bar{\mathbf{x}})
        = \bigl[\sin(2\pi\mathbf{B}\bar{\mathbf{x}})\;\big\|\;\cos(2\pi\mathbf{B}\bar{\mathbf{x}})\bigr]
          \in \mathbb{R}^{2D},
    \end{equation}
    where $\mathbf{B} \in \mathbb{R}^{D\times 2}$, $\mathbf{B} \sim \mathcal{N}(\mathbf{0},\,\sigma_{\text{RFF}}^{2}\mathbf{I}_D)$,
 and $\sigma_{\text{RFF}}$ is the frequency bandwidth.
    $\mathbf{B}$ is sampled once at initialisation and frozen, therefore, this layer has no learnable
    parameters. Finally, the output $\boldsymbol{\phi}(\bar{\mathbf{x}}) \in \mathbb{R}^{2D}$ feeds the
    residual backbone.

\textbf{Residual backbone.}
The backbone consists of $L$ stacked residual blocks with hidden width $H$.
Let $\mathbf{h}^{(\ell)}$ denote the hidden representation at the input of block $\ell$,
with $\mathbf{h}^{(0)} \in \mathbb{R}^{2D}$ the Fourier feature embedding.
The first block ($\ell{=}0$) reduces the feature dimension from $2D$ to $H$,
while blocks $\ell{=}1,\ldots,L{-}1$ maintain width $H$ throughout.
Block $\ell$ computes
\begin{equation}
\begin{split}
    \mathbf{h}^{(\ell+1)}
    &= \mathrm{Dropout}_p\!\Bigl(\mathrm{GELU}\bigl(\mathrm{LayerNorm}( \\
    &\qquad \mathbf{W}^{(\ell)}\mathbf{h}^{(\ell)}
        + \mathbf{b}^{(\ell)})\bigr)\Bigr)
      + \mathbf{P}^{(\ell)}\mathbf{h}^{(\ell)},
\end{split}
\end{equation}
where $\mathbf{W}^{(\ell)} \in \mathbb{R}^{H \times H_{\ell}}$ and
$\mathbf{b}^{(\ell)} \in \mathbb{R}^{H}$ are the main linear weight and bias,
with input width $H_0 = 2D$ for the first block and $H_\ell = H$ thereafter.
The skip-connection operator $\mathbf{P}^{(\ell)}$ is
\begin{equation}
    \mathbf{P}^{(\ell)} =
    \begin{cases}
        \mathbf{W}_{\text{proj}}^{(0)} \in \mathbb{R}^{H \times 2D}, & \ell = 0, \\[2pt]
        \mathbf{I}_{H}, & \ell = 1,\ldots,L{-}1,
    \end{cases}
\end{equation}
where $\mathbf{I}_{H}$ is the $H \times H$ identity matrix.
The bias-free projection $\mathbf{W}_{\text{proj}}^{(0)}$ aligns the skip branch with the hidden width.

    \textbf{Normal-Inverse-Gamma output head.}
    The final hidden state $\mathbf{h}^{(L)} \in \mathbb{R}^{H}$ is projected by a linear layer
    $\mathbf{W}_{\text{out}} \in \mathbb{R}^{4 \times H}$ to four scalar logits, which are split
    and passed through positivity-enforcing activations to produce the NIG parameters:
    $
        \nu = \exp(\cdot),\quad
        \alpha = \exp(\cdot) + 1,\quad
        \beta = \exp(\cdot),
    $
    while $\gamma$ is output directly (linear, unconstrained).
    A single forward pass thus yields $\mu_e(\mathbf{x}) = \gamma(\mathbf{x})$ and both uncertainties in closed form.

    \subsection{Continual Learning Pipeline}

    The FERN model is optimized by minimizing the evidential regression loss: $\mathcal{L}_{\text{EDL}} = \mathcal{L}_{\text{NLL}} + \lambda\,\mathcal{L}_{\text{reg}},$
    where $\mathcal{L}_{\text{NLL}}$ is the NIG negative log-likelihood and
    $\mathcal{L}_{\text{reg}} = |y - \gamma|(2\nu + \alpha)$ penalizes placing high evidence on
    incorrect predictions~\cite{amini2020deep}.
    Before training at each episode, observation targets are standardized to
    zero mean and unit variance, which keeps the NIG parameters in a stable
    numeric range as the dataset grows.
    Optimization relies on an adaptive first-order optimizer with
    learning-rate annealing, and gradient norms are clipped to prevent the
    exponential activations in the NIG head from diverging.

    \textbf{Warm-start across episodes.}
    The weights $\boldsymbol{\Phi}^{(e)}$ at the start of episode $e > 0$ are initialized from the best checkpoint of episode $e-1$, so the model retains the field structure learned so far while fine-tuning on the expanded dataset. To avoid loss spikes at episode boundaries, where the exponential NIG activations are numerically sensitive, the learning rate is scaled down by a fine-tune factor and ramped up by a short linear warmup. Training uses early stopping, and the best-loss checkpoint is carried forward. 

    \textbf{Total-uncertainty-driven active sensing loop.}
    After the model update at episode $e$, the total predictive uncertainty $\sigma_{\text{total}}^{2}$ in the Eqn.~\eqref{eqn:total_uncertainty}
    is evaluated over the uniform discretization $\{\mathbf{x}_i\}_{i=1}^{M}$ of $\mathcal{D}$; its epistemic part is large where little evidence has accumulated (small $\nu$), and its aleatoric part captures measurement noise. A batch of $n_{\text{b}}$ waypoints is drawn by systematic importance sampling proportional to $\sigma_{\text{total}}$ (Sec.~\ref{subsec:IS}), measured, and appended to the training set, $\mathcal{S}_{e+1} = \mathcal{S}_e \cup \{(\mathbf{x}^{*}_k, y^{*}_k)\}_{k=1}^{n_{\text{b}}}$. Every episode retrains on the \emph{entire} cumulative dataset, reconciling new evidence with previously learned structure.

\textbf{Complexity.}
 Although FERN, as a neural network, lacks the formal performance guarantees of nonparametric models such as GPs, its computational cost is well characterized. FERN requires no matrix factorization: each training step costs $\mathcal{O}(\bar{B}(\bar{D}\bar{d}+\bar{P}))$, where $\bar{B}$ is the batch size, $\bar{D}$ the number of Fourier features, $\bar{d}$ the input dimension, and $\bar{P}$ the number of network parameters. A single $\mathcal{O}(\bar{D}\bar{d}+\bar{P})$ forward pass returns the mean together with aleatoric and epistemic uncertainty, avoiding the cubic cost of GP-based methods.

    \section{Information-theoretic Trajectory Planning}
    \subsection{Importance Sampling over Uncertainty Maps}
 \label{subsec:IS}

    After each model update, the FERN provides a closed-form total predictive
    uncertainty map $\sigma_{\text{total}}^{2}$ (Eq.~\eqref{eqn:total_uncertainty})
    over the full domain.  
    Because the evidence parameter $\nu$ grows only where data has been collected, the map remains high in unexplored regions and decays where observations accumulate. Low importance weights in previously sampled regions thus steer the planner away from revisits, eliminating the need for explicit occupancy or visitation bookkeeping~\cite{hollinger2014sampling,julian2012distributed}.    
    We select the next-best sample location using the total variance $\sigma_{\text{total}}^{2}$ instead of $\sigma_{\text{epi}}^{2}$, a design choice motivated by the recent theoretical analysis of DER~\cite{jurgens2024epistemic}. We weight by $\sigma_{\text{total}}$ rather than $\sigma_{\text{total}}^{2}$: the variance over-concentrates samples on a few dominant peaks, whereas the square root compresses its dynamic range and spreads the budget more evenly while still prioritising high-uncertainty locations.

\textbf{Importance weights.}
We maintain a fixed set of $M$ sample locations drawn uniformly over the domain $\mathcal{D}$. After each model update, we evaluate the total predictive uncertainty $\sigma_{\text{total}}$ at every location. Because their scale shifts as measurements arrive, we assign each sample $i$ a normalized importance weight $w_i$, defined as the uncertainty at that location divided by the sum of the uncertainties over all $M$ samples.

\textbf{Systematic resampling.}
We draw $n_{\text{b}}$ locations from $\{\mathbf{x}_i\}_{i=1}^{M}$ in proportion to $\{w_i\}$ using \emph{systematic resampling}, which matches the weight vector in expectation at lower variance than independent multinomial draws. We draw a single offset $u_0 \sim \mathrm{Unif}[0,\,n_{\text{b}}^{-1}]$ and place $n_{\text{b}}$ evenly spaced pointers on the cumulative weight vector. The $k$-th pointer selects the first location whose cumulative weight reaches it,
\begin{equation}
    \mathbf{x}^{*}_k
    = \argmin_{\mathbf{x}_i}\!\left\{
        i \;\middle|\;
        \sum_{j=1}^{i} w_j \;\geq\; u_0 + \frac{k-1}{n_{\text{b}}}
      \right\},
    \quad k = 1, \ldots, n_{\text{b}},
    \label{eq:systematic}
\end{equation}
which yields the next-episode collection set $\mathcal{C}^{*} = \{\mathbf{x}^{*}_k\}_{k=1}^{n_{\text{b}}}$. The even pointer spacing concentrates samples in high-uncertainty regions while spreading them over every zone that holds appreciable uncertainty mass. Thus it avoids the collapse that greedy $\argmax$ selection suffers when one peak dominates the uncertainty map. \rev{Since consecutive pointers are $1/n_{\text{b}}$ apart, location $i$ receives either $\lfloor n_{\text{b}} w_i \rfloor$ or $\lceil n_{\text{b}} w_i \rceil$ samples, so the realised allocation matches the target weights to within one sample. Ergodic coverage~\cite{mathew2011metrics,miller2015ergodic} also matches a target distribution, but its guarantee is asymptotic for a fixed target, whereas ours is recomputed after every model update.}

    \subsection{Trajectory Generation for Next-Best Sample Locations}
    We adopt a decoupled planning approach~\cite{lavalle2006planning} that first computes a geometric path over the selected informative waypoints and then smooths it into a kinematically feasible trajectory. Because reduced transit distance directly increases the data collection budget available within a fixed mission duration, we formulate waypoint ordering as an open Euclidean Travelling Salesman Problem (TSP) path and solve it with an off-the-shelf LKH solver~\cite{helsgaun2017extension} that efficiently plans an ordering while minimizing unnecessary travel.

Before solving the TSP, we filter waypoints locating within a coverage radius $r_{\text{cov}}$, eliminating redundant visits where a single visit already covers nearby measurement locations. Let $\widetilde{\mathcal{C}}^{*} = \{\widetilde{\mathbf{x}}^{*}_{1},\ldots,\widetilde{\mathbf{x}}^{*}_{\tilde n_{\text{b}}}\}$ denote the resulting reduced collection set, and let $\mathbf{x}_0$ denote the robot's current spatial position. The path is obtained by solving:
\begin{equation}
    \pi^{*}
    = \argmin_{\pi \in \Pi_{\tilde n_{\text{b}}}}
      \bigl\|\widetilde{\mathbf{x}}^{*}_{\pi(1)} - \mathbf{x}_0\bigr\|
      +
      \sum_{q=1}^{\tilde n_{\text{b}}-1}
      \bigl\|
      \widetilde{\mathbf{x}}^{*}_{\pi(q+1)}
      -
      \widetilde{\mathbf{x}}^{*}_{\pi(q)}
      \bigr\|,
    \label{eq:tsp}
\end{equation}
where $\Pi_{\tilde n_{\text{b}}}$ is the set of all permutations of $\{1,\ldots,\tilde n_{\text{b}}\}$. Anchoring the first term at $\mathbf{x}_0$ preserves spatial continuity across episodes without requiring a separate repositioning motion.
Given the ordered sequence $\{\widetilde{\mathbf{x}}^{*}_{\pi^{*}(q)}\}_{q=1}^{\tilde n_{\text{b}}}$, we generate a kinematically feasible trajectory following~\cite{chen2024poam}, respecting the robot's velocity limit $v_{\max}$.

    \section{Experiment}\label{sec:experiment}

\begin{table*}[htb]
\vspace{6pt}
\centering
\caption{Benchmark comparison across eight geospatial environments. \emph{Right}:
uncertainty-driven importance sampling, 20 episodes, reported as mean $\pm$
standard deviation over 10 seeds at the final episode. \emph{Left}: the
full-coverage reference, in which a measurement is
taken at every evaluation location, from a single run at the final
episode (2500 samples). RMSE is in metres, MSLL in nats; lower is better for
both. The best result per metric and environment is highlighted in
\textbf{bold}, within each panel.}
\label{tab:results}

\setlength{\tabcolsep}{3pt}
\renewcommand{\arraystretch}{1.25}

\begin{adjustbox}{max width=\textwidth}
\begin{tabular}{|c|c|c|c|c||c|c|c|c|c|c|c|c|}
\hline
\multirow{3}{*}{Environment}
& \multicolumn{4}{c||}{Full coverage, eval points }
& \multicolumn{8}{c|}{Uncertainty-driven IS (20 episodes, 10 seeds)} \\
\cline{2-13}
& \multicolumn{2}{c|}{FERN}
& \multicolumn{2}{c||}{POAM~\cite{chen2024poam}}
& \multicolumn{2}{c|}{FERN}
& \multicolumn{2}{c|}{POAM~\cite{chen2024poam}}
& \multicolumn{2}{c|}{SSGP~\cite{bui2017streaming}}
& \multicolumn{2}{c|}{OVC~\cite{maddox2021conditioning}} \\
\cline{2-13}
& RMSE $\downarrow$ & MSLL $\downarrow$
& RMSE $\downarrow$ & MSLL $\downarrow$
& RMSE $\downarrow$ & MSLL $\downarrow$
& RMSE $\downarrow$ & MSLL $\downarrow$
& RMSE $\downarrow$ & MSLL $\downarrow$
& RMSE $\downarrow$ & MSLL $\downarrow$ \\
\hline

Env1
& \textbf{1.42} & \textbf{-3.51} & 13.31 & -1.57
& \textbf{6.059$\pm$0.443} & \textbf{-2.372$\pm$0.134}
& 13.460$\pm$0.260 & -1.597$\pm$0.023
& 184.900$\pm$63.000 & 6.333$\pm$1.710
& 16.740$\pm$0.530 & -1.352$\pm$0.032 \\
\hline

Env2
& \textbf{1.24} & \textbf{-3.50} & 7.72 & -1.78
& \textbf{4.326$\pm$0.298} & \textbf{-2.389$\pm$0.083}
& 7.999$\pm$0.230 & -1.783$\pm$0.024
& 83.200$\pm$20.990 & 8.488$\pm$3.580
& 9.968$\pm$0.743 & -1.512$\pm$0.070 \\
\hline

Env3
& \textbf{1.32} & \textbf{-3.31} & 5.62 & -2.04
& \textbf{2.494$\pm$0.437} & \textbf{-2.917$\pm$0.115}
& 5.709$\pm$0.242 & -2.075$\pm$0.040
& 134.900$\pm$55.300 & 22.870$\pm$9.710
& 9.581$\pm$1.744 & -1.536$\pm$0.145 \\
\hline

Env4
& \textbf{1.68} & \textbf{-3.77} & 4.08 & -2.50
& \textbf{1.826$\pm$0.220} & \textbf{-3.187$\pm$0.089}
& 3.999$\pm$0.417 & -2.597$\pm$0.096
& 224.100$\pm$54.100 & 34.250$\pm$12.740
& 9.499$\pm$1.378 & -1.711$\pm$0.134 \\
\hline

Env5
& \textbf{1.12} & \textbf{-3.75} & 3.83 & -2.59
& \textbf{1.978$\pm$0.144} & \textbf{-3.161$\pm$0.072}
& 4.066$\pm$0.183 & -2.593$\pm$0.035
& 163.600$\pm$65.600 & 25.650$\pm$8.020
& 6.191$\pm$0.262 & -2.127$\pm$0.036 \\
\hline

Env6
& \textbf{1.92} & \textbf{-2.61} & 13.09 & -0.94
& \textbf{6.040$\pm$0.421} & \textbf{-1.729$\pm$0.116}
& 13.840$\pm$0.300 & -0.9261$\pm$0.0189
& 218.000$\pm$86.500 & 5.244$\pm$2.514
& 16.850$\pm$0.340 & -0.6973$\pm$0.0223 \\
\hline

Env7
& \textbf{1.56} & \textbf{-3.48} & 10.07 & -1.62
& \textbf{4.286$\pm$0.552} & \textbf{-2.678$\pm$0.113}
& 10.240$\pm$0.330 & -1.678$\pm$0.030
& 253.700$\pm$168.900 & 8.224$\pm$3.665
& 14.800$\pm$0.530 & -1.269$\pm$0.031 \\
\hline

Env8
& \textbf{1.29} & \textbf{-3.36} & 17.98 & -1.16
& \textbf{7.650$\pm$0.704} & \textbf{-2.073$\pm$0.171}
& 16.970$\pm$0.490 & -1.245$\pm$0.027
& 154.600$\pm$60.000 & 2.579$\pm$1.449
& 20.540$\pm$0.520 & -1.034$\pm$0.019 \\
\hline

\end{tabular}
\end{adjustbox}
\end{table*}

All experiments were performed on a desktop computer running Ubuntu 24.04 LTS, equipped with an AMD Ryzen 9 9950X CPU operating at 4.30 GHz, 64 GB of RAM, and an NVIDIA RTX 4090 GPU. To assess deployment readiness, we also evaluate latency, memory footprint, and accuracy on a low-end general-purpose laptop with an NVIDIA GeForce MX450 GPU (2\,GB dedicated memory, $\approx$25\,W power budget).
We construct the ground-truth scalar-field environments from digital elevation maps released by the NASA Shuttle Radar Topography Mission (SRTM)~\cite{farr2007shuttle}, mapping each map to a $31 \times 31$ metre workspace. Eight environments are selected to cover diverse spatial structures. Env1 (n17e073), Env3 (n35w107), and Env7 (n45w123) include both smooth, low-elevation areas and localised high-relief regions. Env4 (n42e054) and Env5 (n43w080) contain sharp transitions between flat basins and steep terrain, while Env2 (n18e045), Env6 (n44w111), and Env8 (n47w124) introduce ridge-dominated terrain, enclosed valley-like regions, and dense high-frequency surface variations. 
Besides these SRTM environments, we simulated water quality parameter monitoring from water temperature data collected in situ by an ASV carrying a YSI EXO2 sonde, and simulated the coastal marshland site of the physical experiment (Section~\ref{subsec:physical}) from USGS 3DEP raster data~\cite{sugarbaker20143d}.

\subsection{Benchmark Results}
\label{subsec:benchmark}

We benchmarked FERN against POAM~\cite{chen2024poam}, SSGP~\cite{bui2017streaming}, and OVC~\cite{maddox2021conditioning} across all eight environments (Env1--Env8). For every environment, we used ten fixed seeds from 0 to 9, with each run comprising 20 episodes and 300 sampled points per episode. All methods are each trained for 3000 training steps per episode. Prediction accuracy is quantified with Root Mean Square Error (RMSE), and uncertainty calibration is quantified with the Mean Standardized Log Loss (MSLL) metric. To isolate the contribution of the uncertainty decomposition, we additionally compare two FERN acquisition variants that differ only in the importance-sampling signal: calibrated total uncertainty $\sigma_{\text{total}}$ versus the epistemic component $\sigma_{\text{epi}}$ alone. 
Table~\ref{tab:results} also reports a full-coverage baseline (all 2500 evaluation locations sampled) for two models, separating a model's contribution from the sampling strategies.

\begin{figure}[t]
    \centering
    \includegraphics[width=0.49\textwidth]{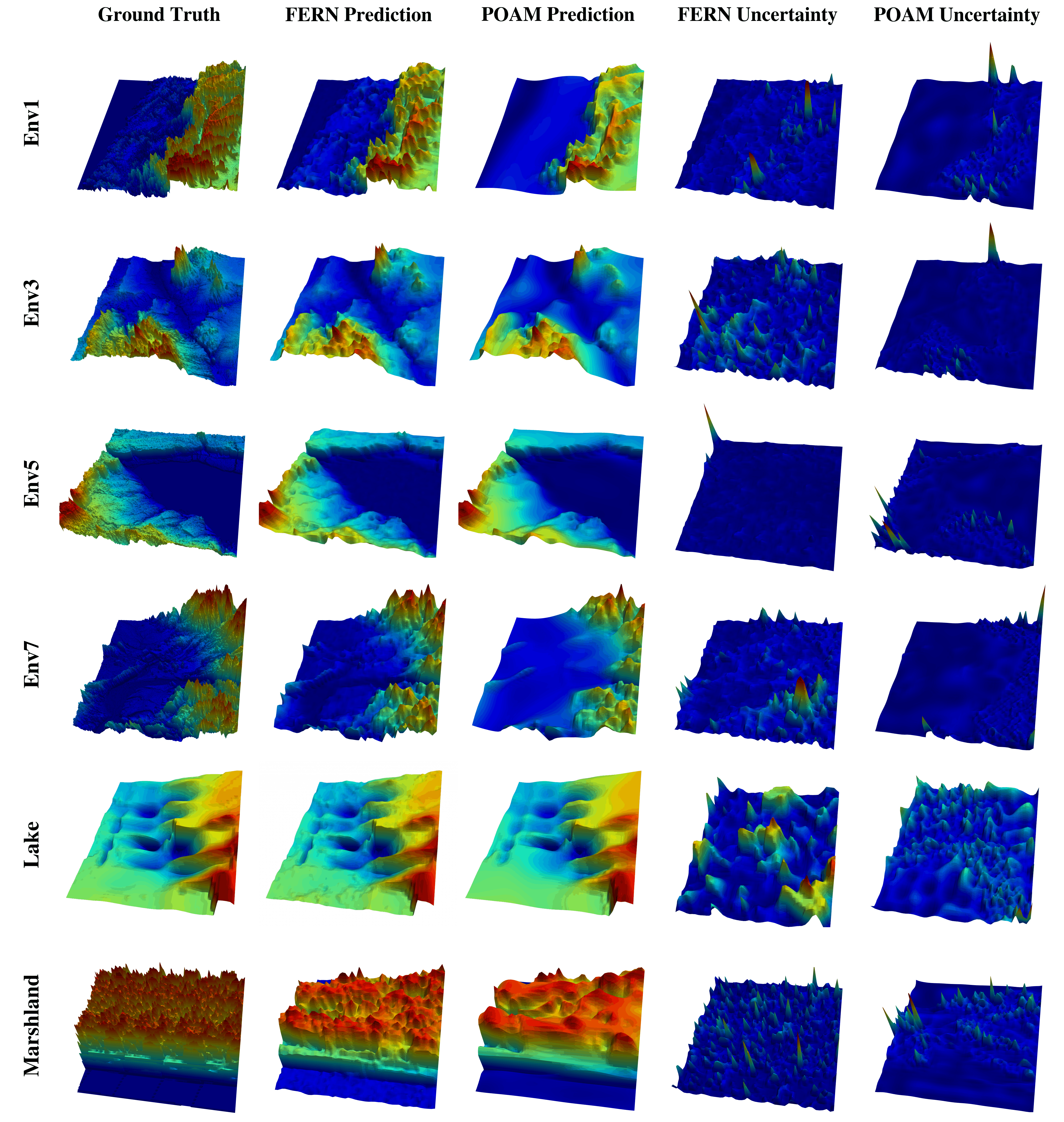}
    \caption{Qualitative comparisons of predictions and predictive uncertainty show FERN outperforming POAM across six environments: four SRTM terrain maps (Env1, Env3, Env5, Env7), a lake surface temperature field (Lake), and a coastal marsh elevation map (Marshland).}
    \label{fig:qualitative_comparison}
\end{figure}

\textbf{Prediction accuracy (RMSE).}
As shown in Table~\ref{tab:results}, FERN achieves the lowest RMSE in all eight environments. Across environments, FERN's RMSE ranges from $1.826$ to $7.650$, compared with $3.999$--$16.970$ for POAM, $6.191$--$20.540$ for OVC, and $83.2$--$253.7$ for SSGP. Averaged across the eight environments, FERN's RMSE is $54.0\%$ lower than POAM's, $67.6\%$ lower than OVC's, and $97.3\%$ lower than SSGP's.  FERN also generalizes beyond elevation mapping: RMSE reaches $0.0082\pm0.0003$ on the lake and $0.0248$ on the marshland. These differences are also evident qualitatively in Fig.~\ref{fig:qualitative_comparison}, including the Lake and Marshland panels, where FERN preserves fine-grained spatial detail that POAM's predictions smooth out. 

Under full coverage, FERN's RMSE ranges from $1.12$ to $1.92$, while POAM's remains at $3.83$--$17.98$ across environments, a gap of comparable magnitude to the one observed under the sparse importance-sampling budget. This indicates that FERN's advantage over POAM comes mainly from its stronger learned representation, not just from better sample allocation: even with exhaustive measurements, POAM's GP model cannot match FERN's prediction accuracy in the nonstationary terrains.

\textbf{Uncertainty Calibration (MSLL).}
Uncertainty calibration is critical in RIG because samples are gathered sequentially. Table~\ref{tab:results} reports MSLL, in nats, for all eight environments, where lower values indicate better uncertainty calibration. FERN achieves the lowest MSLL in every environment. Its MSLL values range from $-3.187$ to $-1.729$, while POAM ranges from $-2.597$ to $-0.926$, OVC from $-2.127$ to $-0.697$, and SSGP from $2.579$ to $34.250$.  FERN's MSLL improvement ranges from $0.568$ to $1.000$ nats over POAM and $0.877$ to $1.476$ nats over OVC across environments. This is consistent with FERN's evidential head learning the mean and uncertainty jointly, whereas the baselines rely on GP kernel, inducing-point, or conditioning approximations. FERN's calibration extends similarly: MSLL reaches $-1.918\pm0.110$ on the lake and $-2.425$ on the marshland. This contrast is also visible in Fig.~\ref{fig:qualitative_comparison}, where FERN's uncertainty maps track local prediction difficulty while POAM's remains low almost everywhere despite its larger prediction errors.
\begin{figure}[t]
    \centering
    \includegraphics[width=0.97\columnwidth]{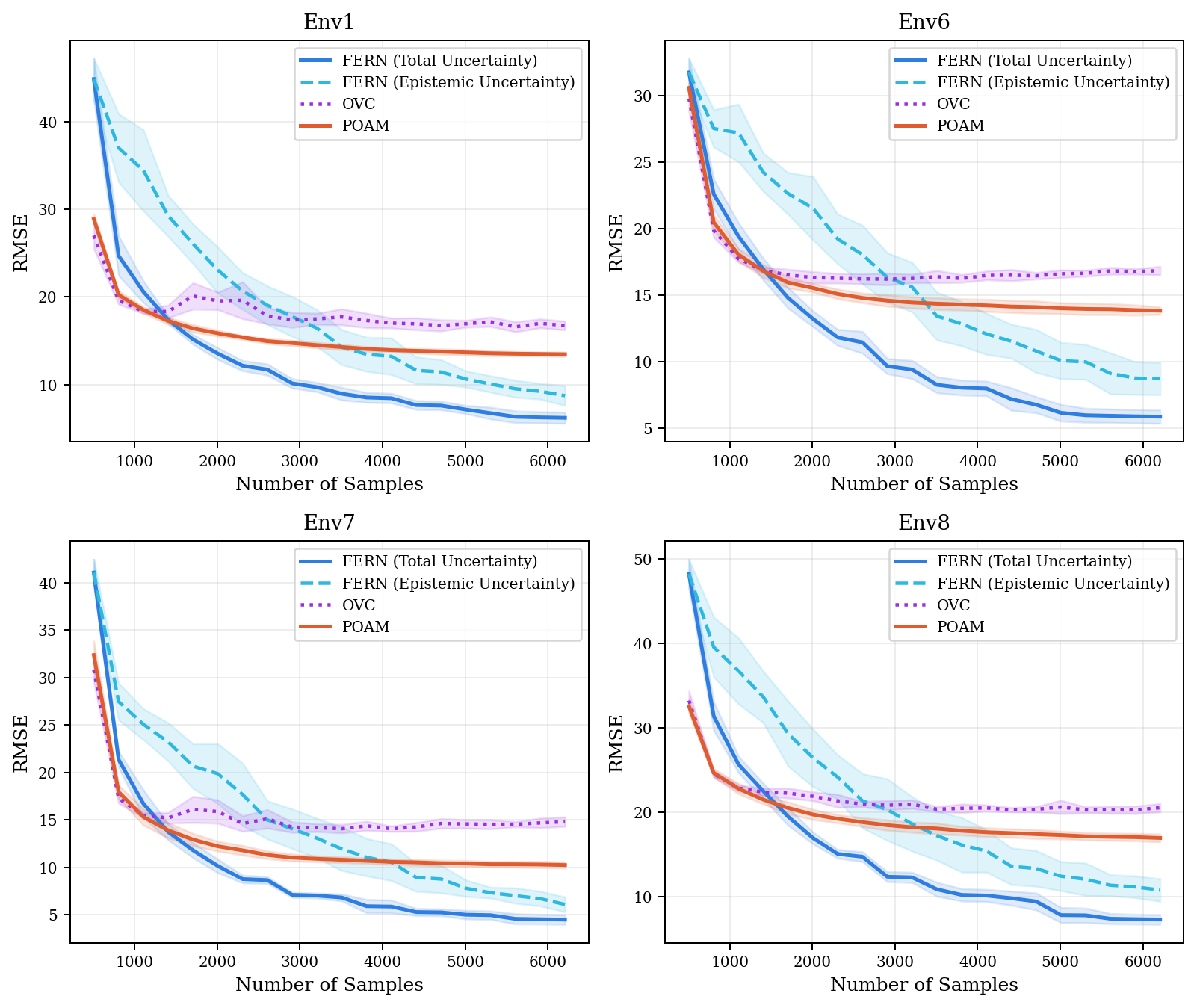}
    \caption{ 
     FERN (Total Uncertainty) consistently achieves the lowest RMSE and the fastest convergence against the state-of-the-art models (POAM (red curve) and OVC (purple curve)) across all four representative environments (Env1, Env6, Env7, and Env8).
 The converging cyan (FERN Epistemic Uncertainty) and blue (FERN Total Uncertainty) curves indicate that the \rev{epistemic} uncertainty becomes reliable once the number of samples exceeds 7000.
     }
    \label{fig:rmse_per_env}
\end{figure}

\textbf{Convergence comparison.}
Figure~\ref{fig:rmse_per_env} shows RMSE versus cumulative samples for four representative environments (Env1, Env6, Env7, and Env8). We compare POAM, OVC, and two FERN variants that differ only in the acquisition signal used for importance sampling: total predictive uncertainty $\sigma_{\text{total}}$ (Eq.~\eqref{eqn:total_uncertainty}) and epistemic uncertainty $\sigma_{\text{epi}}$. SSGP is omitted given its Table~\ref{tab:results} results. POAM and OVC reduce RMSE faster at the beginning, but after enough samples are collected, the total-uncertainty FERN variant overtakes both and reaches a lower error floor. The epistemic-only variant starts more slowly but later converges to a similar final error, suggesting that $\sigma_{\text{total}}$ is more reliable early in a mission, when the aleatoric/epistemic decomposition is still stabilizing. As more observations are collected, the epistemic signal becomes more informative.

\subsection{Marsh Health Monitoring Experiments}
\label{subsec:physical}

To demonstrate FERN's advantage in a real-world environmental monitoring application, we deployed the full pipeline on an AAV over a $157\,\text{m} \times 130\,\text{m}$ coastal marshland site (Fig.~\ref{fig:physical_exp}). USGS 3DEP 1\,m LiDAR data~\cite{sugarbaker20143d} served as the baseline elevation map, with measurement noise $\sigma_{\text{noise}} = 0.02\,\text{m}$. Battery life limited the deployment to three episodes of $n_{\text{b}} = 30$ importance-sampled waypoints each. The selected waypoints were ordered with the LKH-3 TSP solver, yielding a 107-waypoint GPS mission at $35.2\,\text{m}$ AGL that was executed by a DJI Mavic Air. Evaluated against the LiDAR reference on a $40 \times 40$ grid, the resulting trajectory reduces RMSE from $0.200\,\text{m}$ in episode~1 to $0.141\,\text{m}$ in episode~2 and $0.129\,\text{m}$ in episode~3—a cumulative reduction of $35\%$. Fig.~\ref{fig:physical_exp} shows the deployment; the executed trajectory tracks the planned mission. Notably, the planner concentrated waypoints near trench areas where marsh growth is prominent, producing close-range imagery well suited to monitoring vegetation growth patterns.

    \subsection{Ablation Study}
\begin{table}[t]
\vspace{6pt}
\centering
\caption{FERN, POAM (FERN) (POAM~\cite{chen2024poam} with FERN's front-end as its attention network\inbluenote) and POAM~\cite{chen2024poam} under a shared $3{,}600$\,s budget. RMSE (m) and MSLL are final-episode mean $\pm$ std over 10 seeds; \rev{runs that ended before the budget are excluded ($13$ of $80$ for POAM (FERN), $3$ of $80$ for POAM)}; Traj.\ L.\ (m) is the mean distance flown. Lower is better; best RMSE and MSLL in \textbf{bold}.}
\label{tab:ablation_traj_time}

\scriptsize
\setlength{\tabcolsep}{1.5pt}
\renewcommand{\arraystretch}{1.45}

\begin{adjustbox}{max width=\columnwidth}
\begin{tabular}{|c|c|c|c|c|c|c|c|c|c|}
\hline
\multirow{2}{*}{Env}
& \multicolumn{3}{c|}{FERN}
& \multicolumn{3}{c|}{\rev{POAM (FERN)}}
& \multicolumn{3}{c|}{POAM~\cite{chen2024poam}} \\
\cline{2-10}
& RMSE $\downarrow$ & MSLL $\downarrow$ & Traj. L. $\downarrow$ & \rev{RMSE $\downarrow$} & \rev{MSLL $\downarrow$} & \rev{Traj. L. $\downarrow$} & RMSE $\downarrow$ & MSLL $\downarrow$ & Traj. L. $\downarrow$ \\
\hline
Env1 & \textbf{7.98$\pm$0.80} & \textbf{-2.13$\pm$0.18} & 3383.7 & \rev{14.13$\pm$0.70} & \rev{-1.64$\pm$0.12} & \rev{3309.3} & 14.55$\pm$0.29 & -1.87$\pm$0.05 & 3343.9 \\
\hline
Env2 & \textbf{6.02$\pm$0.30} & -1.75$\pm$0.16 & 3382.1 & \rev{8.78$\pm$0.40} & \rev{-1.66$\pm$0.04} & \rev{3298.0} & 8.65$\pm$0.17 & \textbf{-1.75$\pm$0.06} & 3352.6 \\
\hline
Env3 & \textbf{3.44$\pm$0.32} & \textbf{-2.64$\pm$0.09} & 3377.0 & \rev{8.04$\pm$3.03} & \rev{-1.79$\pm$0.32} & \rev{3302.0} & 7.71$\pm$0.50 & -1.95$\pm$0.06 & 3386.7 \\
\hline
Env4 & \textbf{2.25$\pm$0.21} & \textbf{-2.97$\pm$0.04} & 3378.4 & \rev{9.35$\pm$2.88} & \rev{-1.80$\pm$0.34} & \rev{3279.4} & 5.49$\pm$0.18 & -2.35$\pm$0.03 & 3377.5 \\
\hline
Env5 & \textbf{2.37$\pm$0.24} & \textbf{-2.97$\pm$0.06} & 3374.7 & \rev{6.88$\pm$1.71} & \rev{-2.08$\pm$0.27} & \rev{3319.8} & 5.55$\pm$0.29 & -2.38$\pm$0.06 & 3420.6 \\
\hline
Env6 & \textbf{6.61$\pm$0.69} & \textbf{-1.48$\pm$0.13} & 3374.1 & \rev{13.42$\pm$1.37} & \rev{-0.95$\pm$0.10} & \rev{3301.0} & 14.59$\pm$0.25 & -0.89$\pm$0.02 & 3387.3 \\
\hline
Env7 & \textbf{5.62$\pm$0.50} & \textbf{-2.39$\pm$0.08} & 3379.3 & \rev{12.02$\pm$1.34} & \rev{-1.56$\pm$0.12} & \rev{3330.5} & 12.82$\pm$0.30 & -1.75$\pm$0.07 & 3363.1 \\
\hline
Env8 & \textbf{8.35$\pm$0.78} & \textbf{-1.80$\pm$0.15} & 3380.4 & \rev{16.98$\pm$0.85} & \rev{-1.35$\pm$0.07} & \rev{3306.0} & 19.38$\pm$0.59 & -1.43$\pm$0.03 & 3329.2 \\
\hline
\end{tabular}
\end{adjustbox}
\end{table}
This ablation compares FERN against POAM~\cite{chen2024poam}\textemdash the strongest 
baseline in Table~\ref{tab:results}, under the mission time budget to test 
the central hypothesis of this work: calibrated, disentangled 
aleatoric/epistemic uncertainty enables a RIG system to build higher-fidelity 
maps. \rev{To separate that hypothesis from the capacity of the network
that carries it, Table~\ref{tab:ablation_traj_time} includes a third arm, POAM (FERN), in
which POAM's attentive kernel is parameterised by FERN's front-end in place of its
original two-layer MLP.}
FERN applies importance sampling over the calibrated 
$\sigma_{\text{total}}$ map and TSP-optimized open-path planning to select 
multiple informative locations per episode, whereas POAM uses a greedy 
single-goal MaxEntropy planner. We therefore expect FERN to achieve lower
RMSE and better-calibrated MSLL under the same measurement budget. 
We further isolate the source of this advantage through three analyses: the Fourier
encoding, myopic acquisition, and performance on resource-constrained hardware.

\textbf{POAM pipeline.}
We run POAM following the exact protocol in~\cite{chen2024poam}. After a $50$-point Bézier pilot survey, POAM runs until its cumulative navigation time reaches a $3{,}600$-second budget, over a $50\!\times\!50$ evaluation grid. At each decision epoch, its \emph{MaxEntropy} planner selects one goal from $1{,}000$ candidates using the entropy--distance scoring rule; the robot navigates there via a differential-drive model and updates a streaming sparse GP with an attentive kernel and $500$ inducing points. \rev{Its attention network is the one from the original formulation: two tanh hidden layers of width $10$ and a softmax over $\mathrm{dim\_output}=10$ lengthscale basis elements spanning $0.05$--$0.5$, optimised with $10$ ELBO steps per decision epoch.}

\rev{\textbf{POAM (FERN) pipeline.}
This arm changes one thing in the pipeline above: the two-layer attention network is
replaced by FERN's front-end architecture, a frozen random Fourier lift followed by three
residual GELU blocks, at width $256$ \rev{($398{,}090$ parameters, $2.4\times$ the FERN arm below)}. Everything else is inherited from the POAM protocol, including the
attentive-kernel algebra, the streaming sparse GP, the $500$ inducing points, the ELBO
objective and the MaxEntropy planner, so the arm isolates the effect of
attention-network capacity alone. The arm is also less
numerically stable than the original. Of its $80$ runs, $13$ ended before the budget with
a non-positive-definite covariance in the streaming variational update, against $3$ of
$80$ for POAM, leaving $5$--$10$ completed seeds per environment (Env4 and Env5 have $5$);
the reported means use the completed runs.}
\begin{table*}[t]
\vspace{6pt}
\centering
\caption{
\textbf{(a)}~FERN with and without Fourier encoding (final episode).
\textbf{(b)}~POAM vs.\ FERN under the same myopic \textsc{MaxEntropy} planner and a matched budget, isolating the regression model from the sampling strategy. POAM updates incrementally ($\approx$610 updates per run), whereas FERN retrains fully.
\textbf{(c)}~FERN runtime for the fixed-time-budget runs of Table~\ref{tab:ablation_traj_time} on an RTX 4090 and an MX450: \emph{Infer} is one forward pass over the $50\times50$ grid, \emph{Update} is per-episode retraining, and \emph{Total} is cumulative mission compute.
RMSE in metres, MSLL in nats ($\downarrow$ better); best results in (a) and (b) in \textbf{bold}.}
\label{tab:ablation_fourier}
\label{tab:myopic_acquisition}
\label{tab:hw_summary}
\scriptsize
\setlength{\tabcolsep}{2.0 pt}
\renewcommand{\arraystretch}{1.25}
\begin{adjustbox}{max width=\textwidth}

\begin{tabular}{|c|c|c|c|c||c|c|c|c||c|c|c|c|c|c|}
\hline
\multirow{3}{*}{Env}
& \multicolumn{4}{c||}{\textbf{(a) Fourier-encoding ablation}}
& \multicolumn{4}{c||}{\textbf{(b) Myopic acquisition (\textsc{MaxEntropy})}}
& \multicolumn{6}{c|}{\textbf{(c) FERN runtime (fixed-time budget)}} \\
\cline{2-15}
& \multicolumn{2}{c|}{FERN (Fourier Enc.)}
& \multicolumn{2}{c||}{FERN (no Fourier Enc.)}
& \multicolumn{2}{c|}{POAM~\cite{chen2024poam}}
& \multicolumn{2}{c||}{FERN-MaxEnt}
& \multicolumn{3}{c|}{RTX 4090 (24\,GB, 450\,W)}
& \multicolumn{3}{c|}{MX450 (2\,GB, $\approx$25\,W)} \\
\cline{2-15}
& RMSE $\downarrow$ & MSLL $\downarrow$
& RMSE $\downarrow$ & MSLL $\downarrow$
& RMSE $\downarrow$ & MSLL $\downarrow$
& RMSE $\downarrow$ & MSLL $\downarrow$
& Infer (ms) & Update (s) & Total (s)
& Infer (ms) & Update (s) & Total (s) \\
\hline
Env1 & \textbf{6.059$\pm$0.443} & \textbf{-2.372$\pm$0.134} & 9.727$\pm$0.442 & -1.068$\pm$0.093
     & \textbf{14.46$\pm$0.25} & \textbf{-1.98$\pm$0.09} & 31.57$\pm$2.39 & 1.20$\pm$0.25
     & 2.89$\pm$0.28 & 7.58$\pm$6.09 & 37.9$\pm$6.8 & 8.94$\pm$1.27 & 19.89$\pm$16.09 & 99.5$\pm$15.1 \\
\hline
Env2 & \textbf{4.326$\pm$0.298} & \textbf{-2.389$\pm$0.083} & 6.782$\pm$0.388 & -1.052$\pm$0.125
     & \textbf{9.43$\pm$0.64} & \textbf{-1.66$\pm$0.10} & 20.04$\pm$1.96 & -0.76$\pm$0.12
     & 2.88$\pm$0.20 & 8.30$\pm$6.49 & 41.5$\pm$0.6 & 9.02$\pm$2.00 & 20.67$\pm$16.37 & 103.4$\pm$7.5 \\
\hline
Env3 & \textbf{2.494$\pm$0.437} & \textbf{-2.917$\pm$0.115} & 4.328$\pm$0.238 & -1.830$\pm$0.085
     & \textbf{7.25$\pm$1.09} & \textbf{-2.03$\pm$0.20} & 26.11$\pm$3.61 & 0.29$\pm$0.19
     & 2.89$\pm$0.23 & 6.96$\pm$5.74 & 34.8$\pm$8.9 & 8.94$\pm$1.02 & 16.61$\pm$13.79 & 83.1$\pm$22.9 \\
\hline
Env4 & \textbf{1.826$\pm$0.220} & \textbf{-3.187$\pm$0.089} & 3.280$\pm$0.137 & -2.227$\pm$0.062
     & \textbf{7.29$\pm$0.95} & \textbf{-2.01$\pm$0.22} & 24.33$\pm$4.92 & 0.88$\pm$0.27
     & 2.87$\pm$0.20 & 5.61$\pm$4.41 & 28.1$\pm$7.3 & 9.03$\pm$1.65 & 15.81$\pm$12.92 & 79.1$\pm$20.9 \\
\hline
Env5 & \textbf{1.978$\pm$0.144} & \textbf{-3.161$\pm$0.072} & 3.505$\pm$0.231 & -2.480$\pm$0.063
     & \textbf{5.82$\pm$1.93} & \textbf{-2.37$\pm$0.28} & 24.88$\pm$3.11 & -0.21$\pm$0.05
     & 2.89$\pm$0.19 & 4.91$\pm$3.38 & 24.5$\pm$0.3 & 8.85$\pm$0.96 & 12.71$\pm$9.51 & 63.6$\pm$5.4 \\
\hline
Env6 & \textbf{6.040$\pm$0.421} & \textbf{-1.729$\pm$0.116} & 10.986$\pm$0.341 & 0.293$\pm$0.099
     & \textbf{15.79$\pm$1.96} & \textbf{-0.81$\pm$0.12} & 24.95$\pm$2.87 & 1.50$\pm$0.42
     & 2.89$\pm$0.22 & 8.26$\pm$6.46 & 41.3$\pm$0.8 & 8.81$\pm$1.08 & 20.69$\pm$16.71 & 103.5$\pm$4.5 \\
\hline
Env7 & \textbf{4.286$\pm$0.552} & \textbf{-2.678$\pm$0.113} & 8.165$\pm$0.460 & -1.233$\pm$0.064
     & \textbf{13.45$\pm$1.77} & \textbf{-1.75$\pm$0.19} & 34.66$\pm$4.13 & 0.76$\pm$0.16
     & 2.90$\pm$0.23 & 5.92$\pm$4.81 & 29.6$\pm$8.5 & 8.69$\pm$0.63 & 16.50$\pm$13.96 & 82.5$\pm$24.3 \\
\hline
Env8 & \textbf{7.650$\pm$0.704} & \textbf{-2.073$\pm$0.171} & 10.997$\pm$0.364 & -0.424$\pm$0.076
     & \textbf{18.80$\pm$0.40} & \textbf{-1.53$\pm$0.07} & 47.70$\pm$5.67 & 1.19$\pm$0.21
     & 2.88$\pm$0.21 & 7.92$\pm$6.28 & 39.6$\pm$5.3 & 8.79$\pm$1.03 & 20.79$\pm$16.64 & 104.0$\pm$5.8 \\
\hline
\end{tabular}
\end{adjustbox}
\end{table*}

\textbf{FERN pipeline.}
Each FERN run begins with the same $50$-point Bézier pilot survey and proceeds until the  $3{,}600$-second time budget is reached. \rev{These runs use a lighter FERN ($D{=}H{=}128$, $165{,}504$ parameters) than Sec.~\ref{sec:uq} ($D{=}H{=}256$); under the protocol of Table~\ref{tab:results} the two widths differ by $0.9\%$ in RMSE on Env1.} Every episode, FERN is retrained from a warm-started checkpoint for up to $800$ training steps (patience $100$, AdamW, lr $5\!\times\!10^{-3}$, batch $512$, $\lambda=5.00$). From the resulting $50\!\times\!50$ uncertainty map, $n_{\text{b}}=1{,}000$ query points are chosen per episode via \rev{systematic} importance sampling; points within $4\,\mathrm{m}$ are merged into flight waypoints and ordered with LKH-3 (5 restarts, $500$ trials) into an open path $\pi^{*}$ (Eq.~\ref{eq:tsp}).

\textbf{Prediction accuracy (RMSE).}
Table~\ref{tab:ablation_traj_time} reports final-episode RMSE, MSLL, and trajectory length for FERN\rev{, POAM (FERN)} and POAM under the shared time budget. FERN achieves lower RMSE in every environment, ranging from $2.25$ to $8.35$ versus $5.49$--$19.38$ for POAM \rev{and $6.88$--$16.98$ for POAM (FERN)}, an average reduction of $1.4$--$2.4\times$ \rev{over POAM} across environments ($51.9\%$ on average)\rev{, and $1.5$--$4.2\times$ over POAM (FERN) ($53.6\%$ on average)}. This suggests that FERN's calibrated uncertainty map and batch importance sampling extract more informative measurements than POAM's greedy single-goal planner under the same time budget, consistent with Fig.~\ref{fig:qualitative_comparison}, where FERN better preserves localized ridges and valleys that POAM's predictions smooth out. \rev{Averaged over the eight environments the transplanted arm reaches $11.20$, beside POAM's own $11.09$ and well away from FERN's $5.33$, helping POAM in four environments and hurting it in four. Attention-network capacity is therefore not what separates the two methods.}

\textbf{Uncertainty calibration (MSLL).}
FERN also achieves better-calibrated MSLL than POAM in seven of eight environments, with Env2 essentially tied ($-1.75$ vs.\ $-1.75$). \rev{In} Env6 ($-1.48$ vs.\ $-0.89$) and Env8 ($-1.80$ vs.\ $-1.43$), the two highest-variation terrains, POAM's wider GP intervals fail to keep pace with its much larger RMSE. FERN's uncertainty tracks local prediction difficulty more responsively than POAM's comparatively flat GP variance (Fig.~\ref{fig:qualitative_comparison}). As a result, the batch importance-sampling planner improves accuracy and calibration together rather than trading one for the other under a fixed time budget. \rev{The transplanted front-end does not improve calibration either: its MSLL is worse than POAM's own in seven of eight environments ($-1.60$ against $-1.80$ on average), so the calibration advantage follows the evidential head rather than the backbone that produces the attention weights.}

\textbf{Trajectory length under a fixed time budget.}
Table~\ref{tab:ablation_traj_time} reports total trajectory length under the shared time
budget. FERN's lengths are strikingly consistent ($3374$--$3384$ m
across environments), while \rev{POAM spans $3329$--$3421$ m and POAM (FERN)
$3279$--$3331$ m.} \rev{All three arms exhaust the $3{,}600$\,s budget, spending the full $3{,}600$ seconds navigating in every completed run.} \rev{The transplanted arm covers less ground than POAM in every
environment ($23$--$101$ m less, $1.9\%$ on average), so the larger attention network does
not buy wider coverage either.}

\textbf{Fourier feature ablation.}
Table~\ref{tab:ablation_fourier}(a) isolates the random Fourier feature (RFF) encoding by replacing it with raw normalized coordinates, holding everything else fixed. The RFF arm reuses FERN's Env1--Env8 run from Table~\ref{tab:results}. Removing RFF raises RMSE ($30.4\%$ to $47.5\%$) and MSLL in every terrain environment, confirming the frozen spectral basis is needed to resolve high-frequency relief that a plain coordinate MLP under-fits. On a lake environment, a smoother temperature field ($1.0\%$ high-frequency content), RFF's RMSE benefit shrinks to $5.7\%$ ($0.0082\pm0.0003$ vs.\ $0.0087\pm0.0007$), but its calibration benefit remains critical: without RFF, MSLL collapses from $-1.918\pm0.110$ to $0.212\pm0.043$. Since this map drives acquisition, RFF remains necessary even on smooth fields.

\textbf{Contribution of the proposed planner.}
To isolate the contribution of the proposed planner, Table~\ref{tab:myopic_acquisition}(b) compares POAM against FERN-MaxEnt, which pairs FERN's regression backbone with POAM's greedy MaxEntropy planner instead of batch importance sampling with TSP routing. FERN-MaxEnt selects and executes one waypoint at a time and, with continual learning disabled, retrains on all collected data at each step under the same sample budget as Table~\ref{tab:results}. In this setting, POAM achieves better RMSE and MSLL in every environment, with RMSE $1.6$--$4.3\times$ lower. POAM updates its sparse GP in closed form at each of its $\approx$610 decision epochs, whereas FERN-MaxEnt retrains its network from scratch at each of its $\approx$1800 epochs, leaving each retrain undertrained. Thus, FERN's gains in Tables~\ref{tab:results} and~\ref{tab:ablation_traj_time} depend on the proposed planner, which collects batches along TSP-routed paths guided by a calibrated uncertainty map.

\textbf{Deployment on resource-constrained hardware.}
We evaluate FERN's memory footprint and latency on the MX450 for the fixed-time-budget runs of Table~\ref{tab:ablation_traj_time}, with per-environment results in Table~\ref{tab:hw_summary}(c).
\emph{Memory:} FERN has 165,504 trainable parameters (0.63\,MiB in FP32) and peaks at 21.7\,MiB of tensor allocation during inference and 27.1\,MiB during training. Including the CUDA context, it occupies 135\,MiB, or 6.6\% of the 2\,GiB available, so memory does not limit deployment.
\emph{Latency:} A forward pass over the $50\times50$ evaluation grid takes 8.69--9.03\,ms on average on the MX450, versus 2.87--2.90\,ms on the RTX~4090. Despite this $\approx$3.1$\times$ slowdown, inference still exceeds 100\,Hz on average. Per-episode model updates are $\approx$2.6$\times$ slower than on the RTX~4090, with per-environment means of 12.71--20.79\,s; even the slowest is under 3\% of the $\approx$720\,s allotted to each of the five episodes. Summed over a mission, updates take 63.6--104.0\,s, at most 2.9\% of the 3,600\,s budget, so the added latency does not affect mission execution.

    \section{Conclusion}\label{sec:conclusion}

We propose FERN, whose closed-form decomposition of epistemic (model) and aleatoric (sensor) uncertainty yields a calibrated total-variance acquisition signal that captures both data scarcity and inherent sensor noise. An information-theoretic planner uses the predicted total-variance map to select the next best sample locations, which are then visited via TSP-based route optimization and kinematically feasible B\'ezier trajectories. Across eight challenging digital elevation mapping environments, FERN achieves an average of $73.0\% \pm 22.1\%$ lower RMSE than state-of-the-art baselines, and ablation studies show that the proposed FERN pipeline yields $51.9\%$ lower RMSE than the GP-based POAM pipeline. FERN also generalizes to a smooth, low-frequency surface water quality field, predicting it with an RMSE of $0.0082 \pm 0.0003$. A physical AAV experiment over a coastal marshland site further demonstrates that the proposed method adaptively targets informative imagery locations, achieving $35\%$ lower RMSE across three episodes. Future work will extend FERN to dynamic spatiotemporal fields, multi-robot coordination, and richer onboard perception settings.

    \bibliography{main}

@inproceedings{best2020decentralised,
  title     = {Decentralised self-organising maps for multi-robot information gathering},
  author    = {Best, Graeme and Hollinger, Geoffrey A},
  booktitle = {Proc. IEEE/RSJ International Conference on Intelligent Robots and Systems},
  pages     = {4790--4797},
  year      = {2020}
}

@inproceedings{chen2022ak,
  title   = {{AK}: {A}ttentive Kernel for Information Gathering},
  author  = {Chen, Weizhe and Khardon, Roni and Liu, Lantao},
  booktitle = {Proc. Robotics: Science and Systems},
  year    = {2022}
}

@article{hollinger2014sampling,
  title   = {Sampling-based robotic information gathering algorithms},
  author  = {Hollinger, Geoffrey A and Sukhatme, Gaurav S},
  journal = {The International Journal of Robotics Research},
  volume  = {33},
  number  = {9},
  pages   = {1271--1287},
  year    = {2014}
}

@article{julian2012distributed,
  title   = {Distributed robotic sensor networks: {A}n information-theoretic approach},
  author  = {Julian, Brian J and Angermann, Michael and Schwager, Mac and Rus, Daniela},
  journal = {The International Journal of Robotics Research},
  volume  = {31},
  number  = {10},
  pages   = {1134--1154},
  year    = {2012}
}

@article{manjanna2022scalable,
  title   = {Scalable multirobot planning for informed spatial sampling},
  author  = {Manjanna, Sandeep and Hsieh, M Ani and Dudek, Greogory},
  journal = {Autonomous Robots},
  volume  = {46},
  number  = {7},
  pages   = {817--829},
  year    = {2022}
}

@article{farr2007shuttle,
  title={The shuttle radar topography mission},
  author={Farr, Tom G and Rosen, Paul A and Caro, Edward and Crippen, Robert and Duren, Riley and Hensley, Scott and Kobrick, Michael and Paller, Mimi and Rodriguez, Ernesto and Roth, Ladislav and others},
  journal={Reviews of Geophysics},
  volume={45},
  number={2},
  year={2007}
}

@inproceedings{ma2017informative,
  title={Informative planning and online learning with sparse gaussian processes},
  author={Ma, Kai-Chieh and Liu, Lantao and Sukhatme, Gaurav S},
  booktitle={Proc. IEEE International Conference on Robotics and Automation },
  pages={4292--4298},
  year={2017}
}

@article{chen2024adaptive,
  title={Adaptive robotic information gathering via non-stationary Gaussian processes},
  author={Chen, Weizhe and Khardon, Roni and Liu, Lantao},
  journal={The International Journal of Robotics Research},
  volume={43},
  number={4},
  pages={405--436},
  year={2024}
}

@inproceedings{chen2024poam,
  title={{POAM}: Probabilistic Online Attentive Mapping for Efficient Robotic Information Gathering},
  author={Chen, Weizhe and Liu, Lantao and Khardon, Roni},
  booktitle = {Proc. Robotics: Science and Systems},
  year={2024}
}

@inproceedings{bui2017streaming,
  title={Streaming sparse {G}aussian process approximations},
  author={Bui, Thang D and Nguyen, Cuong V and Turner, Richard E},
  booktitle={Proc. International Conference on Neural Information Processing Systems},
  pages={3301--3309},
  year={2017}
}

@inproceedings{maddox2021conditioning,
  title={Conditioning Sparse Variational Gaussian Processes for Online Decision-making},
  author={Maddox, Wesley J and Stanton, Samuel and Wilson, Andrew Gordon},
  booktitle={Proc. International Conference on Neural Information Processing Systems},
  pages={6365--6379},
  year={2021}
}

@book{lavalle2006planning,
  title={Planning algorithms},
  author={LaValle, Steven M},
  year={2006},
  publisher={Cambridge university press}
}

@inproceedings{amini2020deep,
  title     = {Deep Evidential Regression},
  author    = {Amini, Alexander and Schwarting, Wilko and Soleimany, Ava and Rus, Daniela},
  booktitle = {Advances in Neural Information Processing Systems},
  volume    = {33},
  pages     = {14927--14937},
  year      = {2020}
}

@inproceedings{tancik2020fourier,
  title     = {Fourier Features Let Networks Learn High Frequency Functions in Low Dimensional Domains},
  author    = {Tancik, Matthew and Srinivasan, Pratul P and Mildenhall, Ben and Fridovich-Keil, Sara and Raghavan, Nithin and Singhal, Utkarsh and Ramamoorthi, Ravi and Barron, Jonathan T and Ng, Ren},
  booktitle = {Advances in Neural Information Processing Systems},
  volume    = {33},
  pages     = {7537--7547},
  year      = {2020}
}

@article{dupeyroux2019antbot,
  title={AntBot: A six-legged walking robot able to home like desert ants in outdoor environments},
  author={Dupeyroux, Julien and Serres, Julien R and Viollet, St{\'e}phane},
  journal={Science Robotics},
  volume={4},
  number={27},
  pages={eaau0307},
  year={2019},
  publisher={American Association for the Advancement of Science}
}

@article{wang2022robotic,
  title={Robotic odor source localization via adaptive bio-inspired navigation using fuzzy inference methods},
  author={Wang, Lingxiao and Pang, Shuo},
  journal={Robotics and Autonomous Systems},
  volume={147},
  pages={103914},
  year={2022},
  publisher={Elsevier}
}

@article{jing2021recent,
  title={Recent progress and trend of robot odor source localization},
  author={Jing, Tao and Meng, Qing-Hao and Ishida, Hiroshi},
  journal={IEEJ Transactions on Electrical and Electronic Engineering},
  volume={16},
  number={7},
  pages={938--953},
  year={2021},
  publisher={Wiley Online Library}
}

@article{kitts2018adaptive,
  title={Adaptive navigation control primitives for multirobot clusters: Extrema finding, contour following, ridge/trench following, and saddle point station keeping},
  author={Kitts, Christopher A and McDonald, Robert T and Neumann, Michael A},
  journal={IEEE Access},
  volume={6},
  pages={17625--17642},
  year={2018},
  publisher={IEEE}
}

@article{lee2021multiple,
  title={Multiple UAV adaptive navigation for three-dimensional scalar fields},
  author={Lee, Robert K and Kitts, Christopher A and Neumann, Michael A and Mcdonald, Robert T},
  journal={IEEE Access},
  volume={9},
  pages={122626--122654},
  year={2021},
  publisher={IEEE}
}

@article{jakkala2026schur,
  title={Schur-MI: Fast Mutual Information for Robotic Information Gathering},
  author={Jakkala, Kalvik and O'Kane, Jason and Akella, Srinivas},
  journal={arXiv preprint arXiv:2602.12346},
  year={2026}
}

@article{helsgaun2017extension,
  title={An extension of the Lin-Kernighan-Helsgaun TSP solver for constrained traveling salesman and vehicle routing problems},
  author={Helsgaun, Keld},
  journal={Roskilde: Roskilde University},
  pages={966--980},
  year={2017}
}

@techreport{sugarbaker20143d,
  title={The 3D Elevation Program initiative: a call for action},
  author={Sugarbaker, Larry J and Constance, Eric W and Heidemann, Hans Karl and Jason, Allyson L and Lukas, Vicki and Saghy, David L and Stoker, Jason M},
  year={2014},
  institution={US Geological Survey}
}

@inproceedings{chen2025distributed,
  title={Distributed multi-robot source seeking in unknown environments with unknown number of sources},
  author={Chen, Lingpeng and Kailas, Siva and Deolasee, Srujan and Luo, Wenhao and Sycara, Katia and Kim, Woojun},
  booktitle={2025 IEEE International Conference on Robotics and Automation (ICRA)},
  pages={7335--7341},
  year={2025},
  organization={IEEE}
}

@inproceedings{ali2023autonomous,
  title={Autonomous navigation, mapping and exploration with gaussian processes},
  author={Ali, Mahmoud and Jardali, Hassan and Roy, Nicholas and Liu, Lantao},
  year={2023},
  organization={Robotics: Science and Systems (RSS)}
}

@InProceedings{bickfordsmith25,
  title = 	 {Rethinking Aleatoric and Epistemic Uncertainty},
  author =       {Bickford Smith, Freddie and Kossen, Jannik and Trollope, Eleanor and Van Der Wilk, Mark and Foster, Adam and Rainforth, Tom},
  booktitle = 	 {Proceedings of the 42nd International Conference on Machine Learning},
  pages = 	 {4345--4359},
  year = 	 {2025},
  volume = 	 {267},
  series = 	 {Proceedings of Machine Learning Research},
  month = 	 {13--19 Jul},
  publisher =    {PMLR}
  
}

@inproceedings{zhu2022nice,
  title={Nice-slam: Neural implicit scalable encoding for slam},
  author={Zhu, Zihan and Peng, Songyou and Larsson, Viktor and Xu, Weiwei and Bao, Hujun and Cui, Zhaopeng and Oswald, Martin R and Pollefeys, Marc},
  booktitle={2022 IEEE/CVF Conference on Computer Vision and Pattern Recognition (CVPR)},
  pages={12776--12786},
  year={2022},
  organization={IEEE}
}

@article{karniadakis2021physics,
  title={Physics-informed machine learning},
  author={Karniadakis, George Em and Kevrekidis, Ioannis G and Lu, Lu and Perdikaris, Paris and Wang, Sifan and Yang, Liu},
  journal={Nature Reviews Physics},
  volume={3},
  number={6},
  pages={422--440},
  year={2021},
  publisher={Nature Publishing Group UK London}
}

@inproceedings{jurgens2024epistemic,
  author       = {Mira J{\"{u}}rgens and
                  Nis Meinert and
                  Viktor Bengs and
                  Eyke H{\"{u}}llermeier and
                  Willem Waegeman},
  title        = {Is Epistemic Uncertainty Faithfully Represented by Evidential Deep
                  Learning Methods?},
  booktitle    = {International Conference on Machine Learning},
  pages        = {22624--22642},
  year         = {2024}
}

@article{mathew2011metrics,
  title={Metrics for ergodicity and design of ergodic dynamics for multi-agent systems},
  author={Mathew, George and Mezi{\'c}, Igor},
  journal={Physica D: Nonlinear Phenomena},
  volume={240},
  number={4-5},
  pages={432--442},
  year={2011},
  publisher={Elsevier}
}

@article{miller2015ergodic,
  title={Ergodic exploration of distributed information},
  author={Miller, Lauren M and Silverman, Yonatan and MacIver, Malcolm A and Murphey, Todd D},
  journal={IEEE Transactions on Robotics},
  volume={32},
  number={1},
  pages={36--52},
  year={2015},
  publisher={IEEE}
}
    \bibliographystyle{IEEEtran}

\end{document}